\documentclass[letterpaper]{article}
\providecommand{\NewCommandCopy}[2]{\let#1#2}
\usepackage{aaai2027}
\pdfmapfile{+newtx.map}
\usepackage[hyphens]{url}
\usepackage{graphicx}
\usepackage{natbib}
\usepackage{caption}
\usepackage{algorithm}
\usepackage{algorithmic}
\usepackage{booktabs}
\usepackage{amsmath}
\usepackage{amssymb}

\newcommand{\ours}{FER-Seg}
\newcommand{\ovs}{OVS}
\newcommand{\miou}{mIoU}
\newcommand{\macc}{mAcc}
\newcommand{\aacc}{aAcc}

\newcommand{\gaincell}[1]{#1}
\newcommand{\losscell}[1]{#1}
\title{Functional Evidence Routing for Retrieval-Augmented Open-Vocabulary Segmentation}
\author{
    Shoulong Liu\textsuperscript{\rm 1},
    Weiqing Min\textsuperscript{\rm 2,\rm 3},
    Guorui Sheng\textsuperscript{\rm 1}\corresponding,
    Shuqiang Jiang\textsuperscript{\rm 2,\rm 3}
}
\affiliations{
    \textsuperscript{\rm 1}School of Computer Science and Artificial Intelligence, Ludong University, Yantai, China\\
    \textsuperscript{\rm 2}State Key Laboratory of AI Safety, Institute of Computing Technology, Chinese Academy of Sciences, Beijing, China\\
    \textsuperscript{\rm 3}University of Chinese Academy of Sciences, Beijing, China\\
    liushoulong@m.ldu.edu.cn, minweiqing@ict.ac.cn, shengguorui@ldu.edu.cn, sqjiang@ict.ac.cn
}

\begin{document}
\maketitle

\begin{abstract}
Open-vocabulary segmentation (\ovs{}) assigns semantic labels to pixels beyond categories fixed during training.
Although retrieval-based \ovs{} improves query-specific adaptation with pixel-annotated examples, treating retrieved support as complete supervision can suppress classes visible in the query yet absent from support.
Our analysis shows that query regions, retrieved examples, and pretrained text embeddings provide distinct, complementary evidence for class-level prediction.
We propose Functional Evidence Routing for Segmentation (\ours{}), which separates evidence contribution from class-level decision authority.
Within this framework, regional consensus identifies support-missing classes for recovery, query--support agreement calibrates retrieved evidence, and text anchoring constrains posterior changes to preserve class identity.
Based on these routed roles, \ours{} performs a provenance-constrained posterior recomposition that transfers candidate-specific corrections while preserving noncandidate pairwise posterior ratios relative to the adapted preservation estimator before mask projection.
Across five matched benchmarks, \ours{} improves the retrieval-based baseline by 1.28--3.42 \miou{} and 3.32--7.15 \macc{} points; controlled analyses confirm these gains stem from provenance routing rather than added capacity or generic confidence rules.
\end{abstract}

\begin{links}
    \link{Code}{https://github.com/LTaiQin/FER-Seg}
\end{links}

\section{Introduction}

Open-vocabulary semantic segmentation (\ovs{}) extends dense prediction beyond categories fixed during training~\cite{groupvit2022,ovseg2023,san2023}, enabling visual systems to operate in open environments where inference-time concepts cannot be specified in advance.
In practice, pretrained image--text models provide this capability by aligning visual representations with class names and transferring broad semantic knowledge to dense prediction~\cite{clip2021,openclip2023}.

However, broad semantic coverage does not specify how each class appears in a particular query.
Retrieval-based \ovs{} addresses this gap by fitting a lightweight predictor to pixel-labeled examples selected for each image, thereby capturing query-specific appearance without target-dataset training~\cite{rns2026}.
The resulting adaptation, however, depends on the labels returned by retrieval.

\begin{figure}[!t]
\centering
\includegraphics[width=\columnwidth]{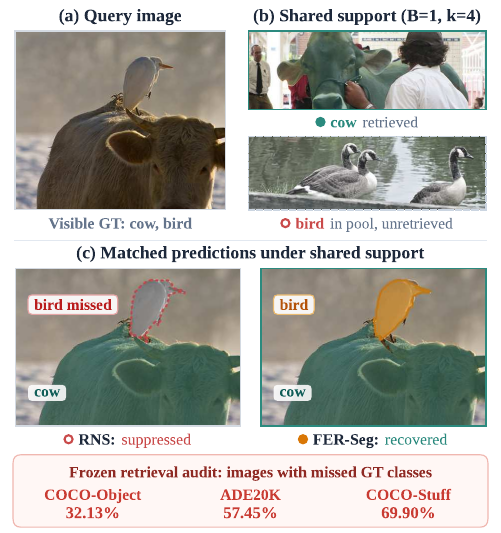}
\caption{Incomplete retrieved support in query-specific \ovs{}. Under shared support (\emph{cow} retrieved; \emph{bird} in the pool but unretrieved), homogeneous adaptation suppresses \emph{bird} while \ours{} recovers it. Bottom: frozen support-miss rates.}
\label{fig:semantic_cue_motivation}
\end{figure}

This dependence creates a mismatch between evidence scope and decision authority.
Retrieved labels certify positive support observations, yet adaptation lets them govern the full vocabulary.
Because retrieval prioritizes visual relevance rather than exhaustive coverage, a missing support label does not establish class absence from the query.
Nevertheless, fitting a retrieved class over the full vocabulary alters its competition with every other class, so support omissions can become unintended negative evidence and suppress visible classes.
In Figure~\ref{fig:semantic_cue_motivation}, shared retrieval covers \emph{cow} but omits \emph{bird} even though \emph{bird} resides in the support pool; homogeneous adaptation consequently suppresses \emph{bird}, whereas \ours{} restores it.
In a frozen five-dataset audit with every \ours{} component disabled, retrieved support misses at least one ground-truth class in 32.13\%, 57.45\%, and 69.90\% of COCO-Object, ADE20K, and COCO-Stuff images, respectively.

Recovering this missing coverage requires assigning each cue only to decisions it can support.
Query regions directly observe the current image and can therefore nominate omitted classes; at least one region ranks the missed class first in as many as 63.04\% of missed-class occurrences.
Retrieved examples instead characterize support-covered classes, and query--support agreement calibrates their relevance.
Indeed, the retrieved-label presence rate differs by as much as 63.05 percentage points between the highest- and lowest-agreement quartiles.
Finally, text embeddings span the vocabulary and provide stable semantics without encoding query-specific appearance.
Together, these decision-dependent reliabilities constitute \emph{functional cue asymmetry}.

Functional cue asymmetry shifts the central design problem from source weighting alone to decision authority.
Accordingly, a cue should revise only the class comparisons for which its provenance provides evidence.
For example, recovery evidence for class $c$ may revise decisions involving $c$, whereas posterior recomposition preserves the relative ordering of any two classes outside the recovery set.
Existing retrieval-based pipelines violate this restriction because, even after filtering or reweighting, a single full-vocabulary estimator lets every source alter every class relation~\cite{rns2026}.

To satisfy this restriction, we propose Functional Evidence Routing for Segmentation (\ours{}), which separates each cue's contribution to posterior estimation from its authority to revise class relations.
Within \ours{}, regional consensus nominates a conservative candidate absent from retrieved support, query--support agreement calibrates retrieved observations, and text embeddings define a stable full-vocabulary reference.
Although these cues contribute to a common evidence set, their roles impose different constraints on complementary recovery and preservation posteriors.
The resulting provenance constraint confines recovery-induced recomposition corrections to nominated classes and, after normalization, preserves every noncandidate pairwise ratio of the adapted preservation posterior before mask projection.
Thus, \ours{} turns functional cue asymmetry into an explicit restriction on adaptation.

Under matched representations, masks, support, and update schedules, \ours{} improves the baseline by 1.28--3.42 \miou{} and 3.32--7.15 \macc{} points across five datasets.
Same-input controls test whether capacity or generic selection explains these gains, while class-level, transfer, and boundary analyses characterize their source and operating regime.

Together, these findings support the following contributions.
\begin{itemize}
    \item We identify functional cue asymmetry in query-specific \ovs{} adaptation. A frozen five-dataset audit shows that incomplete support is prevalent and cue reliability is decision-dependent.
    \item We formulate the principle that evidence provenance should constrain which class relations adaptation may revise. \ours{} instantiates this principle with complementary posteriors and a provenance-constrained recomposition that preserves all noncandidate pairwise ratios relative to the adapted preservation estimator.
    \item Under matched inputs and update schedules, we show consistent gains across five benchmarks. Capacity controls, class-level diagnostics, and transfer tests characterize the mechanism and operating regime.
\end{itemize}

\section{Related Work}

\subsection{Open-Vocabulary Segmentation}
\ovs{} transfers broad image--text semantics to dense prediction.
One line of \ovs{} spatializes image--text semantics through semantic grouping, mask-level CLIP adaptation, or trainable side pathways~\cite{groupvit2022,ovseg2023,san2023}.
Despite their architectural differences, these methods use additional supervision to organize open-vocabulary semantics spatially.

Training-free methods instead retain pretrained encoders and refine the evidence available at inference.
Within this line, dense labels, revised self-attention, and reconstructed patch correlations improve spatial prediction from frozen representations~\cite{maskclip2022,sclip2024,corrclip2025}.
Accordingly, they primarily improve dense representation or spatial interaction.

Beyond refining dense interactions, other methods enrich frozen-model evidence through diffusion-augmented prototypes, retrieval memory, semantic propagation, global--local alignment, or multimodal language-model priors~\cite{freeda2024,knnclip2024,lposs2025,glaclip2026,fsegllava2026}.
Although their mechanisms differ, these approaches improve how evidence is represented, propagated, or contextualized.
\ours{} instead addresses which class relations incomplete query-specific evidence is allowed to revise.

\subsection{Retrieval-Augmented Segmentation}
Few-shot segmentation predicts a query from a small annotated support set.
Within this setting, class-conditioned transfer and prototype alignment improve how support information is propagated to the query~\cite{oneshotseg2017,panet2019}.
Because support is constructed around the target categories, semantic coverage is built into the evaluation protocol.

Retrieval-augmented segmentation removes this assumption by selecting support separately for each query.
Retrieve-and-Segment (RNS) operationalizes this setting by using retrieved pixel-labeled examples for query-specific supervision without target-dataset training~\cite{rns2026}.
Related retrieval-based approaches strengthen visual correspondence via relation-aware image-to-image matching~\cite{rim2024} or refine segment--text reference pairs in a data-centric manner~\cite{reme2025}.
Although retrieval increases visual relevance, the resulting support need not cover every class present in the query.
RNS nevertheless combines retrieved visual support, textual support, and query-derived features within a single full-vocabulary classifier.
Consequently, reference refinement, filtering, or reweighting improves evidence quality without restricting which class relations each source may revise.
\ours{} instead separates evidence contribution from decision authority, applying recovery to nominated candidates and adapted preservation to the remaining classes.

\section{Problem Formulation}

We consider per-image adaptation for \ovs{} with a frozen image encoder, text encoder, and mask generator.
Given a vocabulary $\mathcal{Y}$ of $C$ class names, the frozen image encoder represents a query with normalized region features $Q=\{q_i\}_{i=1}^{N}$.
We sample $B$ annotated training images per class (fixed seed), pool frozen features over class masks into support prototypes, and take the union of each query region's top-$k$ cosine-retrieved prototypes ($B{=}1, k{=}4$, matching RNS) as support features $S=\{s_j\}_{j=1}^{M}$ with labels $y_j$.
The text encoder likewise produces normalized class embeddings, which we stack as $T=[t_1;\ldots;t_C]\in\mathbb{R}^{C\times d}$.
Together, the query and text representations define the frozen region--text similarities and probabilities
$L_{ic}=q_i^\top t_c$ and
$P_{i\cdot}=\operatorname{softmax}(\kappa L_{i\cdot})$.
A linear adapter then maps each region feature to a full-vocabulary posterior
\begin{equation}
\label{eq:linear-adapter}
f_W(x)=\operatorname{softmax}(Wx+b).
\end{equation}
Within the retrieved support, let $\mathcal{Y}_S$ denote the set of observed labels.
Membership in $\mathcal{Y}_S$ certifies a positive support observation, whereas nonmembership indicates only that a class was not observed in the retrieved examples.
A homogeneous objective disregards this distinction because it allows every evidence source to update all class decisions under the same rule.

\paragraph{Design principle.}
Preserving the distinction between unobserved and absent classes requires separating evidence contribution from decision authority.
The former controls how strongly a cue shapes posterior estimation, whereas the latter restricts which class relations that cue may revise.
Under this separation, query--text scores identify a candidate and guide its prototype, query--support agreement calibrates retrieved observations, and text embeddings define a preservation reference.
\ours{} encodes contribution through weighted evidence and formalizes authority with a pre-adaptation provenance mask.
Consequently, at final recomposition, recovery may revise comparisons involving an authorized candidate, while relations between noncandidate classes remain governed by the adapted preservation posterior before mask projection.

\section{Method}

\begin{figure*}[!t]
\centering
\includegraphics[width=\textwidth]{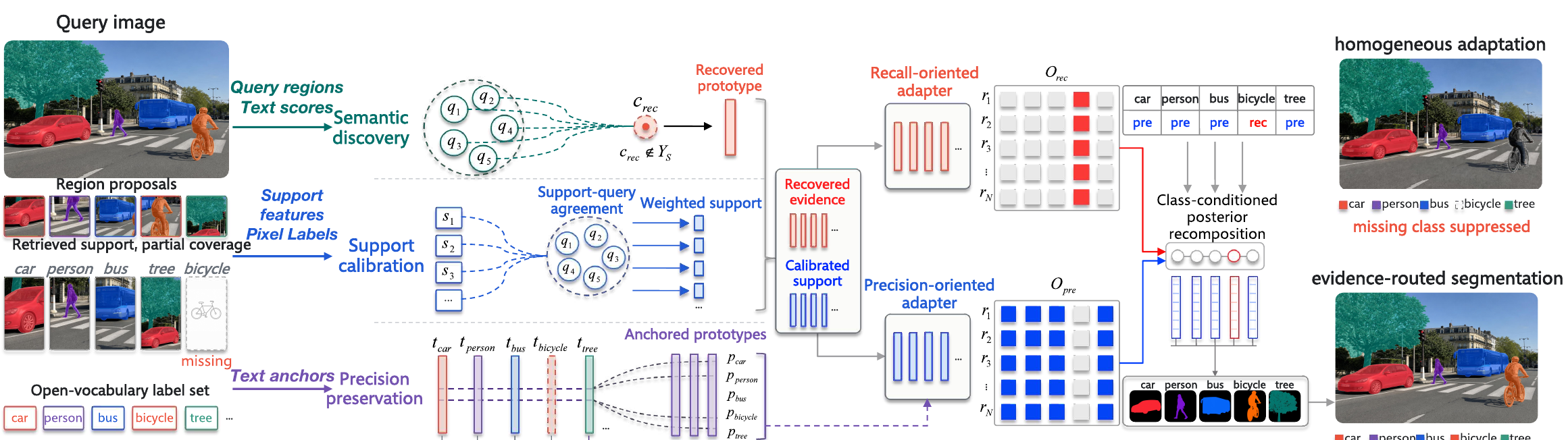}
\caption{Overview of \ours{}. Semantic discovery, support calibration, and text anchoring form shared evidence under role-specific constraints, yielding $O_{\mathrm{rec}}$ and $O_{\mathrm{pre}}$ whose recomposition transfers corrections only to authorized candidates and preserves noncandidate ratios relative to adapted $O_{\mathrm{pre}}$.}
\label{fig:method-overview}
\end{figure*}

Figure~\ref{fig:method-overview} and Algorithm~\ref{alg:fer-seg} outline \ours{} in five stages: support retrieval, role-specific evidence construction, complementary posterior estimation, provenance-constrained recomposition, and shared-mask projection.
Semantic discovery nominates support-missing candidates via query--text consensus, query--support agreement calibrates retrieved support, and text anchoring guides preservation; both adapters share this evidence before recomposition merges their posteriors.

\subsection{Role-Specific Evidence Construction}

\paragraph{Semantic discovery.}
Frozen query--text responses aid discovery but are too noisy for unrestricted pseudo labels, so a class is eligible only when query-region consensus supports it and it is absent from $\mathcal Y_S$.
For region $i$, let $\hat y_i=\arg\max_c L_{ic}$ and $m_i=L_{i,\hat y_i}-\max_{c\ne\hat y_i}L_{ic}$ be its similarity margin.
Class support, mean margin, and regional agreement are
\begin{equation}
\label{eq:region-margin}
\begin{aligned}
\mathcal{R}_c&=\{i\mid\hat y_i=c\},\qquad
\bar m_c=\frac{1}{|\mathcal{R}_c|}\sum_{i\in\mathcal{R}_c}m_i,\\
\rho_c&=\bar m_c\log(1+|\mathcal{R}_c|).
\end{aligned}
\end{equation}
Among non-background classes outside $\mathcal Y_S$, the highest-$\rho_c$ class with mean margin $\bar m_c \ge \tau_m$ ($\tau_m{=}0.02$) defines $\mathcal{C}_{\mathrm{rec}}$ (empty if none qualifies), using only frozen query scores and retrieved labels.

For each $c\in\mathcal C_{\mathrm{rec}}$, we preserve discovery uncertainty along a normalized path between its query prototype and text embedding over $\Lambda{=}\{0.9,0.8,0.6,0.4,0.2,0.0\}$:
\begin{equation}
\label{eq:candidate-path}
\begin{aligned}
z_c&=\operatorname{norm}\!\Bigl(\sum_{i\in\mathcal{R}_c}q_i\Bigr),\\
\tilde x_{c,\lambda}&=\operatorname{norm}\!\left(\lambda z_c+(1-\lambda)t_c\right).
\end{aligned}
\end{equation}
Each point retains soft vocabulary relations via $\tilde y_{c,\lambda}=\operatorname{softmax}(\kappa T\tilde x_{c,\lambda})$ and receives weight $\alpha_{c,\lambda}\propto w_{\mathrm{rec}}r_c$, where $r_c=\operatorname{clip}((\bar m_c-\tau_m)/s_m,r_{\min},r_{\max})$ with $w_{\mathrm{rec}}{=}0.25$, $s_m{=}0.04$, and $[r_{\min},r_{\max}]{=}[0.25,1.0]$ (Table~S19).
Thus, candidate mass scales with reliability without turning a noisy vote into a hard label.

\paragraph{Support calibration.}
Retrieved labels are positive observations, but their relevance to the current query varies.
We therefore represent query--support correspondence as a bipartite relation.
Let $A_{ij}=1$ when region $i$ retrieves support instance $j$, and $A_{ij}=0$ otherwise.
For each support instance associated with at least one query region, we compute its agreement score and map that score to a sample weight
\begin{equation}
\label{eq:support-agreement}
a_j=\frac{\sum_i A_{ij}P_{i,y_j}}{\sum_i A_{ij}},\qquad
v_j=v_{\min}+(v_{\max}-v_{\min})a_j,
\end{equation}
with $[v_{\min},v_{\max}]{=}[0.5,1.5]$.
An instance with no valid association receives the neutral weight $v_j=1$.
This calibration preserves observed labels while reducing the influence of weakly matched appearances.

\paragraph{Text-anchored evidence assembly.}
We assemble the candidate path $\mathcal{P}_{\mathrm{rec}}$ (Eq.~\eqref{eq:candidate-path}) and calibrated retrieved support $\mathcal{H}_S$ (Eq.~\eqref{eq:support-agreement}) together with text-interpolated anchors $\mathcal{H}_A$ and query pseudo terms $\mathcal{P}_0$ into a single weighted evidence set $\mathcal{E}=\mathcal{H}_S\cup\mathcal{H}_A\cup\mathcal{P}_0\cup\mathcal{P}_{\mathrm{rec}}$, isolating posterior constraints from evidence availability.
Each element is a feature--target--weight triple $(x_e,\tilde y_e,u_e)$, where the unnormalized mass $u_e$ combines the inherited class-mass weight with the applicable support-agreement or recovery-reliability factor.
To preserve the relative mass of all sources, one global normalization over the complete evidence set gives
$\alpha_e=u_e/\sum_{e'\in\mathcal E}u_{e'}$.
Using these normalized weights, both posterior estimators minimize the following source-weighted mean
\begin{equation}
\label{eq:evidence-loss}
\begin{aligned}
&|\mathcal E|\,\mathcal{L}_{\mathcal{E}}(W)=
\sum_{j\in\mathcal{H}_S}\alpha_j\,
\mathrm{CE}(f_W(s_j),y_j)\\
&\quad+\beta_{\mathrm{mix}}\!\sum_{a\in\mathcal{H}_A}\alpha_a\,
\mathrm{CE}(f_W(x_a),y_a)\\
&\quad+\beta_{\mathrm{pseudo}}\!\sum_{p\in\mathcal{P}_0\cup\mathcal{P}_{\mathrm{rec}}}\!
\alpha_p\,\mathrm{KL}(\tilde y_p\|f_W(\tilde x_p)).
\end{aligned}
\end{equation}
The source-specific coefficients $\beta_{\mathrm{mix}}$ ($1.5$) and $\beta_{\mathrm{pseudo}}$ ($0.2$) act on globally normalized sample weights, so both estimators share identical evidence and differ only in initialization, text anchoring, and decision authority.

\subsection{Complementary Posterior Estimation}

From the assembled evidence set $\mathcal{E}$, a single full-vocabulary estimator must still balance omitted-class recovery against stability of the remaining class relations.
\ours{} therefore estimates two full-vocabulary posteriors from the same evidence set.
The recall-oriented recovery adapter starts from random weights and follows query-conditioned evidence without a text-anchor penalty.
In contrast, the precision-oriented preservation adapter starts from the text classifier and penalizes departures from its text anchors.
Their optimization problems are
\begin{equation}
\label{eq:dual-opt}
\begin{aligned}
\widehat W_{\mathrm{rec}}
&\approx\arg\min_W \mathcal{L}_{\mathcal{E}}(W),\\
\widehat W_{\mathrm{pre}}
&\approx\arg\min_W
\left[\mathcal{L}_{\mathcal{E}}(W)
+\lambda_{\mathrm{anch}}\mathcal{R}(W,T)\right],\\
\mathcal{R}(W,T)
&=1-\frac{1}{C}\sum_{c=1}^{C}\cos(W_c,t_c),
\end{aligned}
\end{equation}
with anchoring weight $\lambda_{\mathrm{anch}}{=}0.10$.
The two estimators share architecture, evidence, optimizer, and schedule.
They are therefore complementary solutions to the same empirical risk under different constraints rather than independent ensemble members.
This distinction separates adaptation to query appearance from preservation of text-defined class structure.
Accordingly, both estimators predict the full vocabulary with the same unit-temperature softmax (Eq.~\eqref{eq:linear-adapter}),
$O_{\mathrm{rec}}=f_{\widehat W_{\mathrm{rec}}}(Q)$ and
$O_{\mathrm{pre}}=f_{\widehat W_{\mathrm{pre}}}(Q)$.

\subsection{Provenance-Constrained Recomposition}

Given $O_{\mathrm{rec}}$ and $O_{\mathrm{pre}}$ from Eq.~\eqref{eq:dual-opt}, \ours{} enforces decision authority through class-conditioned recomposition rather than global selection or blending.
If $\mathcal C_{\mathrm{rec}}$ is empty, the unused recovery adapter is skipped and $O_{\mathrm{pre}}$ is returned.
Otherwise, for each region--class pair we define the log-posterior difference
\begin{equation}
\label{eq:log-ratio-delta}
\Delta_{ic}=\log O^{(\mathrm{rec})}_{ic}
-\log O^{(\mathrm{pre})}_{ic}.
\end{equation}
The binary provenance mask $g_c=\mathbf 1[c\in\mathcal C_{\mathrm{rec}}]$ is determined before adaptation and is therefore independent of adapted confidence.
The normalized recomposition is
\begin{equation}
\label{eq:recomposition}
\bar O_{ic}=
\frac{O^{(\mathrm{pre})}_{ic}\exp(g_c\Delta_{ic})}
{\sum_{d=1}^{C}O^{(\mathrm{pre})}_{id}\exp(g_d\Delta_{id})}.
\end{equation}
This update applies the recovery-to-preservation ratio only where provenance permits it and leaves the multiplicative correction at one elsewhere.
The equivalent Kullback--Leibler projection has a closed form and adds no inference-time optimization (Supplementary Section~S2.2).

\paragraph{Noncandidate ratio preservation.}
Let $\mathcal P=\mathcal Y\setminus\mathcal C_{\mathrm{rec}}$.
For any $c,d\in\mathcal P$, the common normalizer cancels and
$\bar O_{ic}/\bar O_{id}=O^{(\mathrm{pre})}_{ic}/O^{(\mathrm{pre})}_{id}$.
Thus, before shared-mask projection, only comparisons involving a candidate may change, while every noncandidate pair retains its ratio from the adapted preservation posterior.
Equivalently, Eq.~\eqref{eq:recomposition} establishes a recomposition-stage invariant anchored to the adapted posterior $O_{\mathrm{pre}}$ (Section~S2.1): while both estimators are fitted on the shared evidence set $\mathcal{E}$ under soft text anchoring, final recomposition confines recovery-specific ratio updates exclusively to $\mathcal{C}_{\mathrm{rec}}$.
This invariant is not generally preserved by global blending or post-adaptation confidence routing.
The resulting assignments are then projected through the unchanged mask proposals.

\begin{algorithm}[!t]
\caption{Functional evidence routing}
\label{alg:fer-seg}
\small
\begin{algorithmic}[1]
\STATE \textbf{Input} Query features $Q$, similarities $L$, probabilities $P$, support $(S,y)$, text embeddings $T$, and shared masks
\STATE Define observed labels $\mathcal Y_S$ and derive $\mathcal C_{\mathrm{rec}}\subseteq\mathcal Y\setminus\mathcal Y_S$ from query similarity margins
\STATE Construct query-conditioned prototypes for $\mathcal C_{\mathrm{rec}}$ and calibrate support weights with query--support agreement
\STATE Assemble $\mathcal E$ with text-interpolated anchors and fit the text-anchored preservation adapter
\IF{$\mathcal C_{\mathrm{rec}}\neq\varnothing$}
\STATE Fit the recovery adapter on the same $\mathcal E$
\STATE Recompose $\widetilde O_{ic}=g_cO^{(\mathrm{rec})}_{ic}+(1-g_c)O^{(\mathrm{pre})}_{ic}$ using $g_c=\mathbf 1[c\in\mathcal C_{\mathrm{rec}}]$
\STATE Normalize $\bar O_{i\cdot}=\widetilde O_{i\cdot}/\sum_c\widetilde O_{ic}$
\ELSE
\STATE Set $\bar O=O_{\mathrm{pre}}$
\ENDIF
\STATE \textbf{Output} Shared-mask projection of the assignments induced by $\bar O$
\end{algorithmic}
\end{algorithm}

\begin{table*}[t]
\centering
{\small
\setlength{\tabcolsep}{1mm}
\begin{tabular*}{\textwidth}{@{\extracolsep{\fill}}lp{0.30\textwidth}lrrrrrr@{}}
\toprule
Method & Representation and masks & Support & VOC21 & C59 & Object & Stuff & ADE & City \\
\midrule
\multicolumn{9}{l}{\textit{External training-free OVS methods}} \\
ProxyCLIP~\cite{proxyclip2024} & OpenCLIP-H/14 + DINO-B/8 & None & 65.00 & 39.60 & 38.60 & 26.80 & 24.20 & 42.00 \\
LPOSS+~\cite{lposs2025} & OpenCLIP-B/16 + DINO-B/16 & None & 62.40 & 38.60 & 34.30 & 26.50 & 22.30 & 37.90 \\
CorrCLIP~\cite{corrclip2025} & CLIP-L/14 + DINO-B/8 + SAM2 & None & \textbf{76.70} & 50.80 & 49.40 & 34.00 & 30.70 & 51.10 \\
GLA-CLIP~\cite{glaclip2026} & CLIP-B/16 + DINO-B/8 + GLA & None & 66.30 & 39.90 & 37.70 & 26.90 & 20.00 & 40.80 \\
OV-Stitcher~\cite{ovstitcher2026} & MetaCLIP-B/16 + DINO-B/8 + SAM2 & None & 76.40 & 49.10 & 44.60 & 32.10 & 27.80 & 52.30 \\
\midrule
\multicolumn{9}{l}{\textit{Matched support-adaptation methods}} \\
RNS (CLIP)~\cite{rns2026} & OpenCLIP-B/16 + SAM2.1 & $B{=}1$ & 68.49 & 45.95 & 39.94 & 29.62 & 28.47 & 45.91 \\
\ours{} (CLIP) & OpenCLIP-B/16 + SAM2.1 & $B{=}1$ & 71.22 & 47.24 & 43.35 & 31.02 & 29.75 & 46.41 \\
RNS (DINOv3)~\cite{rns2026} & DINOv3-TXT-L/16 + SAM2.1 & $B{=}1$ & 73.59 & 53.68 & 50.66 & 36.57 & 37.25 & 59.91 \\
\ours{} (DINOv3) & DINOv3-TXT-L/16 + SAM2.1 & $B{=}1$ & 75.11 & \textbf{55.31} & \textbf{51.92} & \textbf{38.14} & \textbf{38.84} & \textbf{60.01} \\
\bottomrule
\end{tabular*}
}
\caption{Absolute \miou{} comparison. External methods provide cross-protocol context; matched RNS--\ours{} pairs use common inputs and evaluation. $B$ denotes support budget per class.}
\label{tab:external-sota-main}
\end{table*}

\begin{figure*}[t]
\centering
\includegraphics[width=\textwidth]{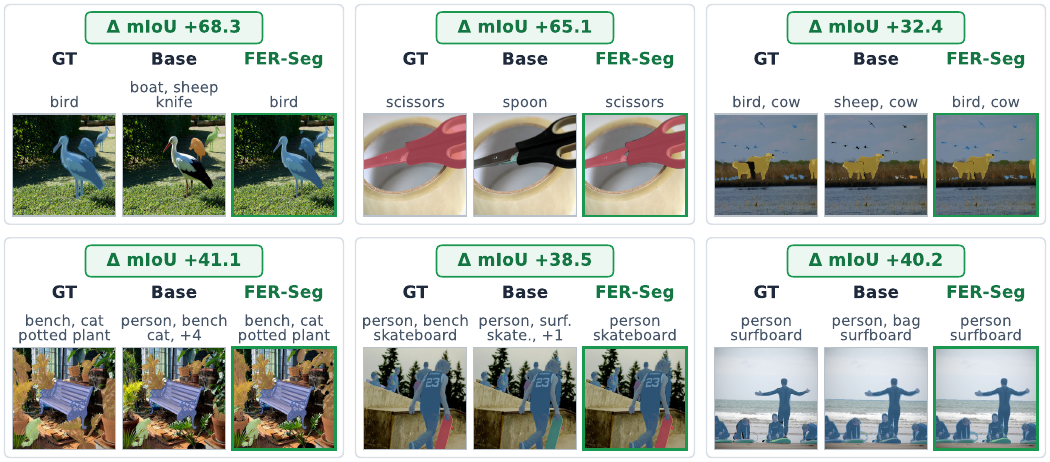}
\caption{COCO-Object cases with a retrieval-missed visible class under shared proposals. Gray text lists present classes, and each badge reports per-image class-averaged IoU change rather than dataset \miou{}. Base often preserves geometry but assigns a support-covered label, whereas \ours{} recovers the omitted class. Supplementary Section~S8 (Figures~S1--S4) adds selected, random, and largest-loss cases.}
\label{fig:main-qualitative}
\end{figure*}

\section{Experiments}

Our experiments evaluate matched gains, isolate functional routing from added capacity, and characterize its transfer and failure regimes.

\subsection{Experimental Setup}

\paragraph{Evaluation protocol.}
We use the public RNS implementation as the matched homogeneous-adaptation baseline, denoted Base in figures and tables~\cite{rns2026}.
All paired runs share frozen features, SAM masks, retrieved support, seeds, optimizer, learning rate, update schedule, and evaluation.
\ours{} adds a text-anchored instance of the same linear adapter, so a capacity-matched control isolates routing from additional model capacity.
Unless otherwise specified, the primary $B{=}1$ setting uses OpenCLIP ViT-B/16 with LAION-2B weights and SAM2.1 Hiera-L masks~\cite{openclip2023,laion5b2022,sam22025}.
\ours{} admits at most one recovery class with margin 0.02.

\paragraph{Datasets and metrics.}
We evaluate COCO-Object and COCO-Stuff~\cite{cocostuff2018}, Pascal VOC 2012~\cite{pascalvoc2010}, ADE20K~\cite{ade20k2017}, and Pascal Context-59~\cite{pascalcontext2014} using \miou{}, \aacc{}, and \macc{}.
Supplementary Sections~S4 and~S7 report per-support-set results and implementation details.

\subsection{Main Results}

Table~\ref{tab:external-sota-main} separates cross-protocol positioning from matched attribution because external methods differ in representations, masks, and protocols, whereas matched RNS--\ours{} pairs share inputs, support, seeds, and evaluation.
Within this controlled comparison, \ours{} improves all five datasets by 1.28--3.42 \miou{} points under OpenCLIP.
\begin{table}[!t]
\centering
{\small
\setlength{\tabcolsep}{1mm}
\begin{tabular*}{\columnwidth}{@{\extracolsep{\fill}}lrrrrrr@{}}
\toprule
& \multicolumn{3}{c}{\macc{} $\uparrow$} & \multicolumn{3}{c}{\aacc{} $\uparrow$} \\
\cmidrule(lr){2-4}\cmidrule(lr){5-7}
Dataset & \multicolumn{1}{c}{Base} & \multicolumn{1}{c}{Ours} & \multicolumn{1}{c}{$\Delta$} & \multicolumn{1}{c}{Base} & \multicolumn{1}{c}{Ours} & \multicolumn{1}{c}{$\Delta$} \\
\midrule
COCO-Object       & 54.55 & 61.70 & \gaincell{+7.15} & 83.76 & 84.34 & \gaincell{+0.58} \\
Pascal VOC 2012   & 80.33 & 85.21 & \gaincell{+4.88} & 91.67 & 92.50 & \gaincell{+0.83} \\
ADE20K            & 43.16 & 47.12 & \gaincell{+3.96} & 70.89 & 70.77 & \losscell{-0.12} \\
COCO-Stuff        & 42.59 & 45.91 & \gaincell{+3.32} & 55.63 & 55.94 & \gaincell{+0.30} \\
Pascal Context-59 & 58.80 & 62.60 & \gaincell{+3.80} & 74.01 & 74.25 & \gaincell{+0.24} \\
\midrule
Macro average & 55.89 & 60.51 & +4.62 & 75.19 & 75.56 & +0.37 \\
\bottomrule
\end{tabular*}
}
\caption{Matched \macc{} and \aacc{} under CLIP+SAM with $B{=}1$, averaged over paired support seeds. Deltas use unrounded means and may differ by 0.01 from displayed subtraction.}
\label{tab:primary-matched-full}
\end{table}

Table~\ref{tab:primary-matched-full} shows corresponding \macc{} gains of 3.32--7.15 points, while \aacc{} remains comparable, with four positive changes and one change of \textminus0.12.
Figure~\ref{fig:main-qualitative} visualizes these corrections, while Supplementary Section~S4 (Table~S3) reports paired OpenCLIP results by support set.

\subsection{Controlled Comparisons and Ablations}

\begin{figure}[!t]
\centering
\includegraphics[width=\columnwidth]{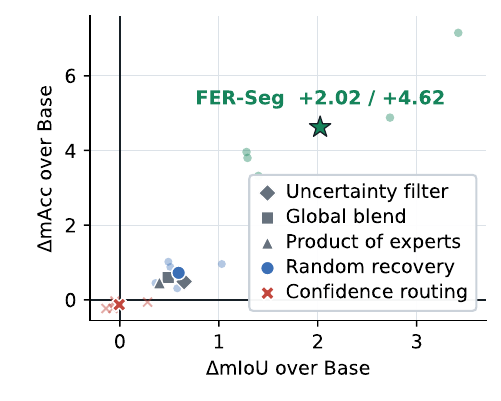}
\caption{Same-input and semantic controls in a shared gain space. Large markers denote five-dataset macro averages. Faint markers show individual datasets for random recovery, confidence-based routing, and \ours{}. The remaining controls are reported as macro averages.}
\label{fig:control-gain-map}
\end{figure}

To determine whether the matched gains require functional routing, Figure~\ref{fig:control-gain-map} places same-input and semantic controls in a common gain space.
All five alternatives remain near Base, with macro changes of \textminus0.01 to +0.65 \miou{} and \textminus0.13 to +0.72 \macc{}.
Random recovery yields only modest gains and confidence-based routing remains near Base, whereas \ours{} reaches +2.02 \miou{} and +4.62 \macc{} on average and occupies the upper-right region on every dataset.
This separation attributes the gains to semantic provenance rather than generic filtering, fusion, or arbitrary class assignment.

Because global fusion is the closest capacity-matched alternative, Table~\ref{tab:main-capacity-matched} holds evidence and adapter capacity fixed while removing class-conditioned routing.
\begin{table}[!t]
\centering
{\small
\setlength{\tabcolsep}{1mm}
\begin{tabular*}{\columnwidth}{@{\extracolsep{\fill}}lrrrrrr@{}}
\toprule
& \multicolumn{2}{c}{\miou{} $\uparrow$} & \multicolumn{2}{c}{\macc{} $\uparrow$} & \multicolumn{2}{c}{\aacc{} $\uparrow$} \\
\cmidrule(lr){2-3}\cmidrule(lr){4-5}\cmidrule(lr){6-7}
Dataset & \multicolumn{1}{c}{Ours} & \multicolumn{1}{c}{$\Delta$} & \multicolumn{1}{c}{Ours} & \multicolumn{1}{c}{$\Delta$} & \multicolumn{1}{c}{Ours} & \multicolumn{1}{c}{$\Delta$} \\
\midrule
COCO-Object & 43.35 & +3.01 & 61.70 & +6.59 & 84.34 & +0.48 \\
Pascal VOC 2012 & 71.22 & +2.16 & 85.21 & +4.23 & 92.50 & +0.47 \\
ADE20K & 29.75 & +1.07 & 47.12 & +3.49 & 70.77 & +0.05 \\
COCO-Stuff & 31.02 & +0.98 & 45.91 & +2.72 & 55.94 & +0.19 \\
Pascal Context-59 & 47.24 & +0.82 & 62.60 & +3.08 & 74.25 & +0.23 \\
\midrule
Macro average & 44.52 & +1.61 & 60.51 & +4.02 & 75.56 & +0.28 \\
\bottomrule
\end{tabular*}
}
\caption{Capacity-matched comparison with the highest-\macc{} global-fusion control selected per dataset. Each metric reports \ours{} and its gain over that control.}
\label{tab:main-capacity-matched}
\end{table}
\ours{} improves all five datasets, confirming that a second adapter and global fusion are insufficient explanations.

With these generic alternatives ruled out, Table~\ref{tab:main-component-factorial} isolates the contributions of the three evidence roles.
Here D, C, and P denote semantic discovery, support calibration, and text-anchored preservation, respectively.
Single-letter and two-letter rows activate one and two roles, while D+C+P denotes \ours{}.
\begin{table}[!t]
\centering
{\small
\begin{tabular*}{\columnwidth}{@{\extracolsep{\fill}}lllllll@{}}
\toprule
& \multicolumn{3}{c}{\miou{} gain} & \multicolumn{3}{c}{\macc{} gain} \\
\cmidrule(lr){2-4}\cmidrule(lr){5-7}
Setting & \multicolumn{1}{c}{Avg.} & \multicolumn{1}{c}{Min} & \multicolumn{1}{c}{Max} & \multicolumn{1}{c}{Avg.} & \multicolumn{1}{c}{Min} & \multicolumn{1}{c}{Max} \\
\midrule
D & +1.11 & +0.63 & +1.55 & +1.47 & +0.74 & +2.44 \\
C & +0.44 & +0.25 & +0.62 & +1.36 & +1.07 & +1.76 \\
P & +0.87 & +0.44 & +1.49 & +1.77 & +1.30 & +2.46 \\
D+C & +1.45 & +1.09 & +1.83 & +3.01 & +1.92 & +4.50 \\
D+P & +1.82 & +1.07 & +3.00 & +3.18 & +2.34 & +4.69 \\
C+P & +0.83 & +0.52 & +1.46 & +3.16 & +2.53 & +4.12 \\
D+C+P & \textbf{+2.00} & \textbf{+1.28} & \textbf{+3.42} & \textbf{+4.97} & \textbf{+3.80} & \textbf{+7.15} \\
\bottomrule
\end{tabular*}
}
\caption{Component factorial over three diagnostic datasets. D, C, and P denote semantic discovery, support calibration, and prediction preservation.}
\label{tab:main-component-factorial}
\end{table}
D+C+P attains the largest average and minimum gains across the three datasets.
Although partial variants slightly exceed it in ADE20K \miou{}, the aggregate result supports complementary utility rather than a formal interaction or per-dataset dominance.

\subsection{Transfer and Boundary Analysis}

Having established the routing effect with OpenCLIP and $B{=}1$, Table~\ref{tab:main-transfer-support} tests feature and support-budget transfer.
\begin{table}[!t]
\centering
{\small
\setlength{\tabcolsep}{1mm}
\begin{tabular*}{\columnwidth}{@{\extracolsep{\fill}}lrrrrrr@{}}
\toprule
& \multicolumn{2}{c}{\miou{} $\uparrow$} & \multicolumn{2}{c}{\macc{} $\uparrow$} & \multicolumn{2}{c}{\aacc{} $\uparrow$} \\
\cmidrule(lr){2-3}\cmidrule(lr){4-5}\cmidrule(lr){6-7}
Dataset & Ours & $\Delta$ & Ours & $\Delta$ & Ours & $\Delta$ \\
\midrule
\multicolumn{7}{l}{\textit{DINOv3-TXT, $B{=}1$}} \\
COCO-Object & 51.92 & +1.27 & 78.19 & +5.54 & 84.92 & -0.13 \\
Pascal VOC 2012 & 75.11 & +1.52 & 92.08 & +6.19 & 93.14 & +0.19 \\
ADE20K & 38.84 & +1.58 & 57.14 & +4.12 & 75.77 & +0.87 \\
COCO-Stuff & 38.14 & +1.58 & 54.86 & +3.17 & 61.52 & +1.39 \\
Pascal Context-59 & 55.31 & +1.63 & 72.21 & +4.87 & 78.97 & +1.19 \\
Macro average & 51.86 & +1.52 & 70.90 & +4.78 & 78.86 & +0.70 \\
\midrule
\multicolumn{7}{l}{\textit{OpenCLIP, $B{=}20$}} \\
COCO-Object & 48.70 & +0.76 & 69.81 & +0.68 & 85.62 & +0.70 \\
Pascal VOC 2012 & 76.23 & +0.17 & 91.96 & +0.24 & 93.93 & +0.15 \\
ADE20K & 38.86 & +0.26 & 57.90 & +0.47 & 75.77 & +0.52 \\
COCO-Stuff & 36.97 & +0.13 & 52.42 & +0.27 & 61.89 & +0.24 \\
Pascal Context-59 & 54.04 & +0.09 & 70.17 & +0.18 & 79.18 & +0.60 \\
\midrule
\multicolumn{7}{l}{\textit{DINOv3-TXT, $B{=}20$}} \\
COCO-Object & 57.21 & +0.15 & 83.67 & +0.25 & 86.73 & +0.14 \\
Pascal VOC 2012 & 81.97 & -0.04 & 95.61 & +0.18 & 95.57 & -0.01 \\
ADE20K & 47.86 & +0.00 & 67.56 & +0.03 & 79.05 & +0.02 \\
COCO-Stuff & 44.27 & +0.18 & 61.03 & +0.21 & 66.52 & +0.24 \\
Pascal Context-59 & 61.90 & +0.09 & 77.56 & +0.20 & 82.77 & +0.05 \\
Macro average & 58.64 & +0.08 & 77.09 & +0.17 & 82.13 & +0.09 \\
Cityscapes & 61.42 & +0.41 & 78.98 & -0.06 & 89.04 & +0.14 \\
\bottomrule
\end{tabular*}
}
\caption{Feature and support-budget transfer. Entries report \ours{} minus matched Base. OpenCLIP $B{=}20$ variants are interpreted per dataset.}
\label{tab:main-transfer-support}
\end{table}
Under matched DINOv3-TXT inputs at $B{=}1$, \ours{} improves its homogeneous baseline on all five datasets by 1.27--1.63 \miou{} and 3.17--6.19 \macc{} points~\cite{dinov32025,dinotxt2025}.
This result confirms transfer beyond OpenCLIP.
At $B{=}20$, the dataset-specific OpenCLIP variants retain positive \miou{} changes of +0.09 to +0.76 points, whereas the shared DINOv3-TXT configuration remains near Base at +0.08 \miou{} and +0.17 \macc{} on average.
These attenuated gains are consistent with reduced recovery headroom under more complete support.
Cityscapes~\cite{cityscapes2016} adds a cross-domain boundary, with a positive \miou{} change and a small \macc{} reduction.

\subsection{Mechanism Analysis}

Table~\ref{tab:main-candidate-risk} examines how candidate quality governs recovery risk by comparing D+C+P with C+P for support seed 100 and grouping accepted candidates by post hoc ground-truth correctness.
\begin{table}[!t]
\centering
{\small
\setlength{\tabcolsep}{1mm}
\begin{tabular*}{\columnwidth}{@{\extracolsep{\fill}}llrr@{}}
\toprule
Outcome & Measure & Min & Max \\
\midrule
Correct & Pooled & +4.71 & +10.16 \\
Correct & Image & +4.44 & +12.22 \\
Correct & Covered & +0.12 & +0.74 \\
Incorrect & Pooled & -0.88 & -0.29 \\
Incorrect & Image & -3.09 & -1.13 \\
Incorrect & Covered & -0.36 & -0.01 \\
\bottomrule
\end{tabular*}
}
\caption{Candidate-dependent $\Delta$\miou{} ranges for D+C+P versus C+P across three datasets. Support seed 100; outcomes are determined post-inference.}
\label{tab:main-candidate-risk}
\end{table}
Within this post hoc analysis, Correct denotes the subset of Missed accepted for recovery and therefore measures efficacy conditional on correct selection.
Pooled aggregates class-level changes, Image reports per-image averages, and Covered evaluates support-covered classes.
Correctly accepted candidates yield substantial gains, whereas incorrectly accepted candidates reduce pooled \miou{} by 0.29--0.88 points and support-covered-class \miou{} by 0.01--0.36 points.
At the image level, 70.3--78.6\% of images with a correctly accepted candidate improve, whereas 70.2--71.7\% of images with an incorrectly accepted candidate decline.

Given these opposite outcomes, Table~\ref{tab:main-adapter-conflict} tests whether routed corrections remain concentrated on the intended subsets relative to a single text-anchored adapter.
\begin{table}[!t]
\centering
{\small
\setlength{\tabcolsep}{1mm}
\begin{tabular*}{\columnwidth}{@{\extracolsep{\fill}}lrrrr@{}}
\toprule
Prediction model & Correct & Missed & Covered & Overall \\
\midrule
Single text-anchored adapter & 4.44 & 4.49 & 47.02 & 38.93 \\
\ours{} & \textbf{29.57} & \textbf{7.89} & \textbf{47.29} & \textbf{39.97} \\
\bottomrule
\end{tabular*}
}
\caption{Class-subset \miou{} for support seed 100, averaged over three datasets. Correct is the correctly accepted subset of Missed; Covered denotes support-covered classes.}
\label{tab:main-adapter-conflict}
\end{table}
\ours{} raises correctly accepted-class \miou{} from 4.44 to 29.57 and retrieval-missed-class \miou{} from 4.49 to 7.89.
In contrast, support-covered-class \miou{} remains nearly unchanged at 47.02 and 47.29.
Thus, corrections concentrate on retrieval-missed classes while leaving support-covered performance nearly unchanged.
Four-seed subset results and failure analyses appear in Supplementary Sections~S6.3, S6.6, and~S8.

\FloatBarrier

\section{Conclusion}

Incomplete retrieved support should not be treated as complete supervision because unobserved classes may remain visible in the query.
\ours{} addresses this failure by separating evidence contribution from class-level decision authority and constraining posterior revision by provenance.
Across five matched benchmarks, it improves \miou{} and \macc{}, with the largest gains on retrieval-missed classes.
Matched controls rule out added capacity and generic selection, while transfer tests show diminishing gains as support coverage increases.
Together, these findings establish evidence provenance as a useful constraint for adaptation from partial semantic supervision.

\section*{Acknowledgments}
This work was supported by the Beijing Natural Science Foundation (JQ24021) and the National Natural Science Foundation of China (62472411 and 62125207).
We also thank the anonymous reviewers and area chairs for their constructive feedback.

\bibliography{references}

\end{document}